\documentclass[10pt]{article}
\usepackage[preprint]{tmlr}
\usepackage{amsmath,amssymb,amsfonts}
\usepackage{graphicx}
\usepackage{booktabs}
\usepackage{array}
\usepackage{float}
\usepackage{hyperref}
\usepackage{url}
\usepackage{microtype}
\hypersetup{hidelinks}
\graphicspath{{figures/}}

\title{\raggedright Compatible Constraint Pools Direct Unseen Capability Formation\thanks{AI assistance disclosure: The author developed the Training--Learning--Inference framework, formulated the constraint-pool hypothesis, directed the interventions, and determined the interpretation. OpenAI Codex implemented, executed, and validated the experiments, generated figures from archived outputs, and assisted with the manuscript. The author verified the evidence and assumes full responsibility.}}
\author{\name Mian Wang \email wangmian945@gmail.com \\
\addr Wuhan Polytechnic University}
\def\month{12}
\def\year{2026}
\def\openreview{\url{https://openreview.net/forum?id=XXXX}}

\begin{document}
\raggedbottom
\maketitle

\begin{abstract}
Training on known targets changes functional readouts on targets absent from the batch. We study when these cross-target responses accumulate into unseen capability. In modular multiplication, two disjoint training pools each leave all 2,304 novel targets at zero accuracy in five seeds. Joint training on the same pools gives $100\%$ novel accuracy in every seed and final signed margins from $+7.54$ to $+12.27$. A matched schedule presents exactly the same number of examples and updates from both pools in separate phases. All six sequential runs remain at zero novel accuracy, with final margins from $-16.28$ to $-26.92$. One 107,328-parameter Transformer reaches $16/16$ direct endpoint accuracy across complete chains of 1, 4, 8, 16, and 32 relations in every seed. Cutting a length-32 chain gives $0/16$; changing one middle relation redirects all endpoint predictions. Gradient descent is also unnecessary: a two-layer Transformer trained entirely by scalar-loss population search reaches $16/16$ in all three seeds, while cut and incompatible controls remain at $0$--$1/16$ and counterfactual relations redirect every answer. In a Transformer trained on opaque alien words without a dictionary, coherent semantic constraints give $99.73\%$--$99.98\%$ held-out accuracy; blocked constraints give $22.88\%$--$28.05\%$, and a counterfactual lexicon redirects accuracy to $99.17\%$--$99.93\%$. These experiments extend finite functional-response dynamics from gradient updates to general training operators. Compatible constraints select a common functional solution, the training operator writes those constraints into a shared state, and the training pool determines whether their responses accumulate together until unseen margins cross the capability boundary.
\end{abstract}

\section{From Finite Response to Constraint-Pool Dynamics}
\label{sec:introduction}

The same parameter state evaluates training targets and targets that never occur in training. A realized training update can therefore change the output of an unseen target. The companion manuscript \emph{Unified Dynamics of Training, Learning, and Inference in Neural Networks} introduces the Training--Learning--Inference (TLI) coordinates: finite functional response and capability as a boundary decision on a continuous readout \citep{anonymous2027tli}. A companion modular-arithmetic study used these coordinates to identify bridge-to-readout dynamics under AdamW: compatible known equations selected a common answer distribution, the direct held-out margin moved toward it, and capability formed when that margin crossed zero \citep{anonymous2026bridges}.

That result leaves three parts of the process unresolved. First, its realized updates came from gradient descent. Second, its compatible paths were short and repeatedly sampled from one training pool. Third, its structural intervention used exact algebra. The present experiments change the training operator, the temporal organization and distance of the constraints, and the relation domain while retaining the same functional coordinates.

Let the training state be $L_t=(\theta_t,\omega_t)$, where $\theta_t$ contains model parameters and $\omega_t$ contains any additional state used by the training algorithm. A training operator $\mathcal U$ acts on a sampled constraint set $\mathcal B_t$:
\begin{equation}
L_{t+1}=\mathcal U(L_t;\mathcal B_t).
\label{eq:update}
\end{equation}
For unseen target $q$ with correct answer $y_q$, define
\begin{equation}
\begin{aligned}
s_{t,q}&=\log p_{L_t}(y_q\mid q),\\
m_{t,q}&=z_{L_t,q}^{y_q}-\max_{k\ne y_q}z_{L_t,q}^{k},\\
R^{\mathcal U}_{t,q}(\mathcal B_t)&=m_{t+1,q}-m_{t,q},\\
C_{t,q}&=\mathbf 1\{m_{t,q}>0\}.
\end{aligned}
\label{eq:response}
\end{equation}
The identity
\begin{equation}
m_{T,q}=m_{0,q}+\sum_{t=0}^{T-1}R^{\mathcal U}_{t,q}(\mathcal B_t)
\label{eq:accumulation}
\end{equation}
holds for gradient, derivative-free, and other state-changing training rules. The operator makes known constraints enter the shared state. Compatible constraints determine the common functional solution implied for $q$. Their organization over time determines whether the resulting responses repeatedly act on the same evolving state.

This distinction separates total exposure from joint constraint. For two complementary pools $A$ and $B$, the schedules
\begin{equation}
L_{\mathrm{joint}}=\mathcal U_{A\cup B}^{\,2n}(L_0),
\qquad
L_{A\rightarrow B}=\mathcal U_B^{\,n}\!\left(\mathcal U_A^{\,n}(L_0)\right)
\label{eq:schedules}
\end{equation}
can contain the same number of updates and the same number of examples from each pool. They need not produce the same response sum in Equation~\ref{eq:accumulation}. Joint sampling lets both constraint families repeatedly correct one shared trajectory. Separate phases let the second family alter a state that is no longer being corrected by the first.

The experiments test five consequences. Complementary constraint families should form capability when jointly trained even when neither family does so alone. Matched sequential exposure should fail when joint correction is required. Long compatible chains should remain effective when every relation participates in the same training process. A derivative-free operator should produce the same structure-dependent capability if it fits the known constraints. A controlled semantic system should preserve the direction, blocking, and counterfactual redirection observed in exact algebra.

\section{Experiments}
\label{sec:experiments}

\subsection{Complementary Pools and Matched Sequential Exposure}
\label{sec:pool-design}

The first system contains the $9,216$ nonzero equations $a\times b=c\pmod{97}$. Each operand receives the two-bit group code $(v-1)\bmod4$. Pool $A$ contains relations that preserve the first bit, pool $B$ contains relations that preserve the second, and the 2,304 targets whose two bits both differ form the novel set $T$. Neither training pool connects $T$ across both bits. Their union permits alternating cross-pool paths.

After deterministic within-pool holdout, $A$ and $B$ each contain 3,072 training equations with identical left- and right-operand frequencies. We train a two-layer, four-head, width-64 post-norm Transformer with AdamW for seeds 101, 202, 303, 404, and 505. Within each seed, A-only, B-only, and Joint begin from byte-identical parameters. Specialists draw 512 examples from one family per update. Joint draws 256 from each. The update count and examples processed per step are identical, while Joint receives half as many family-specific examples as either specialist.

We then match total exposure across schedules for seeds 101, 202, and 303. A$\rightarrow$B resumes the verified 30,000-step A-only state and trains only on $B$ for another 30,000 updates; B$\rightarrow$A reverses the order. Parameters, AdamW moments, and random-number state are retained across the phase boundary. A 60,000-step Joint run processes exactly the same number of $A$ and $B$ examples and the same total number of updates.

The sequential schedules are interventions on whether complementary constraints remain jointly active; the registered endpoint is capability on the 2,304 targets absent from every training schedule.

Every 500 updates, we evaluate all 2,304 novel identities and record true-answer log probability, correct and strongest-competing logits, signed margin, and capability. Persistent H99 is the first of three consecutive evaluations at or above $99\%$ novel capability.

\subsection{Constraint Distance}
\label{sec:distance-design}

The second experiment contains 16 objects across chains of 1, 4, 8, 16, or 32 local relations. A fixed two-layer, four-head Transformer receives a class token, a domain token, and one atomic domain--object token. The same 107,328-parameter architecture is used at every length. Training supplies all adjacent relations but never an endpoint pair. Evaluation supplies only the two endpoint identities; no intermediate relation is presented at test time. Appendix~\ref{app:formulations} gives the exact forward score and loss.

For each chain length, three model seeds receive every compatible local relation. At length 32, three intervention conditions remove the middle relation, replace it with a new random permutation on every update, or replace it with one fixed counterfactual derangement. AdamW fits the local-relation objective for 2,000 full-batch updates. Direct endpoint top-1 accuracy over all 16 objects is the primary result. The design contains 24 runs: 15 complete-chain cells and nine additional length-32 interventions.

\subsection{Derivative-Free Training}
\label{sec:nongrad-design}

The third system uses three domains, 16 objects per domain, and a two-layer, two-head Transformer. Training observes only A$\rightarrow$B and B$\rightarrow$C; evaluation queries A$\rightarrow$C. Inputs contain a class token, domain token, and domain--object identity token; mean-pooled output representations define the distance readout. All 1,768 parameters are searched by a 256-member antithetic population evolution strategy for 1,000 generations using scalar local-relation losses only. The implementation performs no automatic differentiation, backward calls, analytic gradients, finite-difference gradients, or endpoint supervision. Appendix~\ref{app:formulations} specifies the objective and endpoint score.

The complete condition supplies two compatible local maps. The cut condition omits B$\rightarrow$C and independently anchors $C$. The random condition supplies eight mutually incompatible B$\rightarrow$C maps. The counterfactual condition replaces B$\rightarrow$C by one fixed derangement. Seeds 101, 202, and 303 are evaluated under all four conditions.

A minimal 16-dimensional atomic-embedding realization is retained in Appendix~\ref{app:nongrad} as an operator calibration. It uses a population cross-entropy search and reproduces the same condition ordering without a Transformer.

\subsection{Controlled Semantic Compatibility}
\label{sec:semantic-design}

The fourth experiment begins with an ordinary English reference task. Each example describes eight objects through color, shape, size, and material and asks a Transformer to select one. Alien queries contain four opaque words in random order. Supervision gives only the selected object; it supplies no dictionary, aligned translation, property-family label, or logical form.

Each of the 32 alien words denotes one value from four eight-valued property families. The coherent corpus contains 64 overlapping word sets with unique incidence signatures. The blocked corpus preserves sample count and word marginals but leaves 16 pairs observationally indistinguishable. Random pairs the same surface expressions with independently drawn referents. Counterfactual uses a unique family-wise permutation $\pi(v)=v+1\bmod8$. Held-out queries recombine word sets absent from every training condition.

For each seed, one English checkpoint initializes all four alien conditions. Each stage mixes 100,000 English and 100,000 alien examples in the same two-layer Transformer. A dot-product readout selects among eight objects; endpoints are intended/counterfactual alien accuracy, exact training fit, and English retention.

\section{Results}
\label{sec:results}

\subsection{Joint Constraints Reverse the Population Response}
\label{sec:joint-results}

\begin{figure}[!t]
\centering
\includegraphics[width=\linewidth]{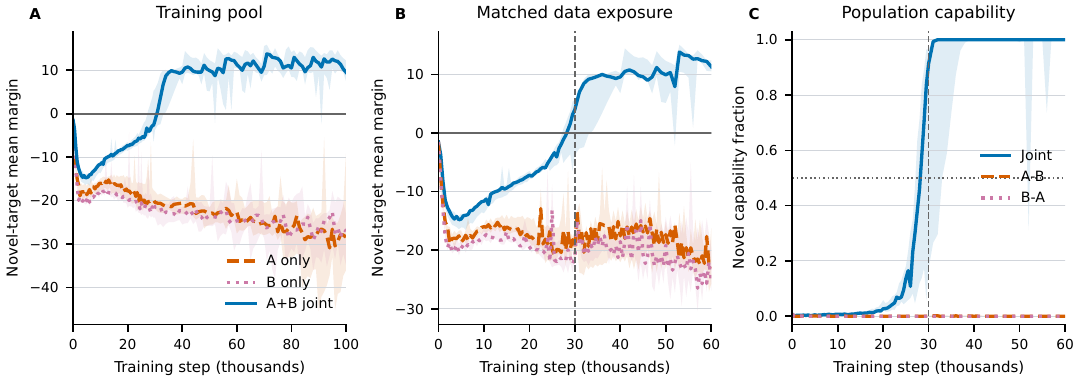}
\caption{Training-pool organization controls the unseen functional response. Lines are cross-seed medians and bands span all seeds. (A) A-only and B-only drive the novel-target mean margin farther below zero, while Joint reverses it and crosses the capability boundary; $n=5$ seeds per condition. (B,C) Joint and sequential schedules contain exactly the same number of updates and examples from each pool for seeds 101, 202, and 303. The dashed vertical line marks the 30,000-update phase boundary. Joint crosses to positive margin and complete population capability. Both sequential orders remain negative with zero capability. The dotted horizontal line in C marks H50.}
\label{fig:pool}
\end{figure}

A-only and B-only finish at zero novel accuracy in all five seeds. Their mean novel margins at 100,000 updates range from $-36.08$ to $-9.17$ and from $-34.81$ to $-23.00$, respectively. Joint reaches $100\%$ in all five seeds, with final margins $+7.54$, $+9.43$, $+9.56$, $+12.27$, and $+10.80$. Persistent H99 begins between 31,000 and 39,000 updates. Every one of the 2,304 novel targets is Joint-persistent and absent from both specialist capabilities in all five seeds.

The matched schedule separates this result from cumulative exposure. At 60,000 updates, the three matched Joint runs have $100\%$ novel accuracy and margins $+10.52$, $+11.32$, and $+12.41$. All six sequential runs have zero novel accuracy. A$\rightarrow$B margins are $-16.28$, $-25.76$, and $-23.08$; B$\rightarrow$A margins are $-25.20$, $-19.53$, and $-26.92$. The sign difference is present before top-1 thresholding. Joint sampling produces a positive population response sum; separate phases push the same target population farther from its capability boundary.

\begin{table}[!t]
\centering
\small
\setlength{\tabcolsep}{5pt}
\caption{Matched modular-97 training-pool outcomes. Accuracy and margin are evaluated on all 2,304 novel targets at the common endpoint.}
\label{tab:pool}
\begin{tabular}{lccc}
\toprule
Schedule & Seeds & Final accuracy & Final mean margin \\
\midrule
A only, 100k & 5 & $0/5$ at $>0$ & $[-36.08,-9.17]$ \\
B only, 100k & 5 & $0/5$ at $>0$ & $[-34.81,-23.00]$ \\
A+B Joint, 100k & 5 & $5/5$ at $100\%$ & $[+7.54,+12.27]$ \\
A+B Joint, 60k & 3 & $3/3$ at $100\%$ & $[+10.52,+12.41]$ \\
A$\rightarrow$B, 60k & 3 & $3/3$ at $0\%$ & $[-25.76,-16.28]$ \\
B$\rightarrow$A, 60k & 3 & $3/3$ at $0\%$ & $[-26.92,-19.53]$ \\
\bottomrule
\end{tabular}
\end{table}

\subsection{Compatible Constraints Survive Distance and a Change of Training Operator}
\label{sec:operator-results}

\begin{figure}[!t]
\centering
\includegraphics[width=\linewidth]{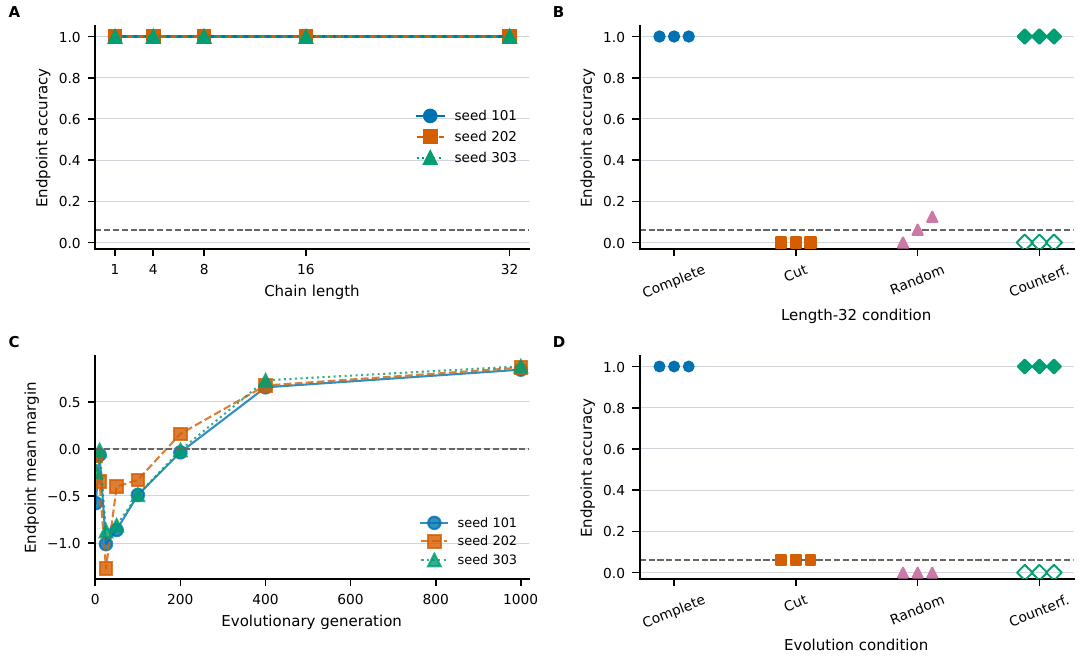}
\caption{Constraint compatibility, distance, and training operator in Transformers. Points retain every seed; the dashed horizontal line in accuracy panels is chance ($1/16$). (A) One fixed Transformer gives $16/16$ direct endpoint accuracy at lengths 1, 4, 8, 16, and 32. (B) Length-32 complete and counterfactual chains succeed; cut and random-incompatible controls fail. Open counterfactual markers show accuracy against the original endpoint. (C) With no gradient computation, population search moves the Transformer endpoint mean margin through zero in every seed. (D) The backpropagation-free complete and counterfactual conditions reach $16/16$; cut and random controls remain at $0$--$1/16$. Open markers show the original endpoint under the counterfactual relation.}
\label{fig:reach}
\end{figure}

Every complete Transformer chain reaches $16/16$ endpoint accuracy at every tested length in every seed. At length 32, cutting the middle relation produces $0/16$ in all three seeds. Randomly changing that relation on every update gives $0/16$, $1/16$, and $2/16$. A fixed counterfactual middle relation yields $16/16$ for the changed endpoint and $0/16$ for the original endpoint in all three seeds. The model, parameter count, optimizer, update budget, and endpoint readout are fixed across the length curve. A local relation change therefore controls the direct answer 32 links away.

The derivative-free Transformer reproduces the same functional chain under a different operator. Complete-condition endpoint mean margin begins below zero and reaches $+0.84$, $+0.86$, and $+0.88$ by generation 1,000. Endpoint accuracy reaches $16/16$ in all three seeds. Cut remains at $1/16$ and random incompatibility at $0/16$. Counterfactual training yields $16/16$ for the changed endpoint and $0/16$ for the original. Every Transformer parameter is population-searched; the logs contain zero gradient evaluations and zero backward calls, and the complete 12-run suite finishes in 113.39 seconds on one RTX 4060 Ti.

The two Transformer systems separate constraint reach from its realization. A 32-link implication is acquired when the compatible relations continually constrain one shared state. A two-link implication is absent when the training operator receives an incomplete or incompatible constraint system. Gradient descent is one operator that realizes known constraints in a shared state; population search supplies another.

\subsection{Semantic Constraints Select and Redirect a Lexicon}
\label{sec:semantic-results}

\begin{figure}[!t]
\centering
\includegraphics[width=\linewidth]{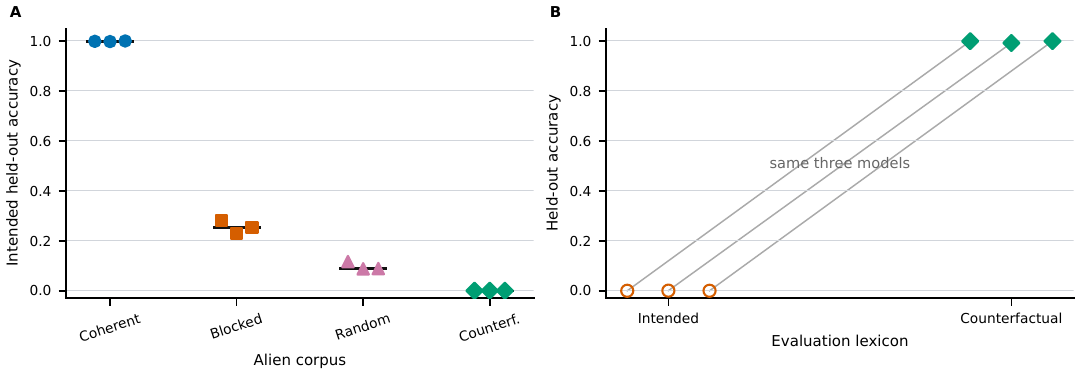}
\caption{Controlled semantic compatibility. (A) Held-out intended-lexicon accuracy for every seed. Black bars mark medians. Coherent overlapping expressions identify the alien meanings; blocked overlap leaves paired meanings unresolved; random supervision has no stable lexicon; counterfactual supervision assigns a different lexicon. (B) The same three counterfactual models score near zero under the intended dictionary and near one under the trained counterfactual dictionary.}
\label{fig:alien}
\end{figure}

Coherent alien training produces intended held-out accuracies of $99.83\%$, $99.73\%$, and $99.98\%$. Blocked training, with the same number of expressions and identical word marginals, produces $28.05\%$, $22.88\%$, and $25.27\%$. Random supervision gives intended accuracies of $11.67\%$, $8.79\%$, and $8.91\%$. Under the counterfactual corpus, intended accuracy is $0.00\%$, $0.05\%$, and $0.00\%$, while accuracy under the counterfactual dictionary is $99.90\%$, $99.17\%$, and $99.93\%$.

All coherent, blocked, and counterfactual runs fit their alien training corpus exactly. English held-out accuracy remains between $99.98\%$ and $100\%$ after every alien stage. The unseen behavior follows the constraint system that the alien corpus identifies. Unique semantic compatibility produces the intended lexicon, ambiguity prevents that identification, and a unique alternative system redirects the held-out capability.

\section{Implications for Training-Pool Design}
\label{sec:training}

The schedule result gives a direct training implication. Samples should be grouped by the complementary constraints they jointly impose on unseen functions. Similarity alone is insufficient: A and B are individually coherent and individually useless for $T$; their union completes the relation system. A compatibility-preserving scheduler would therefore:
\begin{enumerate}
\item represent training examples as constraint-bearing relations over shared entities, attributes, or functions;
\item identify complementary families whose union reduces the functional freedom of target queries; and
\item maintain coverage of those families within the same training pool or repeated optimization window.
\end{enumerate}

This design differs from ordering examples by difficulty \citep{bengio2009curriculum} and from assigning several output tasks to one representation \citep{caruana1997multitask}. Its scheduling unit is a compatible constraint closure. The model need not receive the closure graph or an explicit composition program. The training pool keeps its complementary relations active while the training operator changes one shared state.

For a candidate pool $P$ and target family $Q$, a practical scheduler can estimate closure coverage from observed entities and relation types, then construct batches whose union covers complementary paths. The present experiments establish the mechanism in controlled systems. They also specify the measurable training objective: increase positive finite responses on the target population while retaining the source constraints that determine their direction. Equation~\ref{eq:response} supplies the response measurement, and Equation~\ref{eq:accumulation} connects it to capability formation.

Formal mathematics contains a higher-order version of the same object: a \emph{latent compatible theorem closure}, in which previously established operations and hypotheses jointly determine a theorem not stated in the source collection. A recent 17-million-line Lean proof of the Riemann hypothesis provides a frontier-scale structural instance \citep{lean2026rh}. A dependency reconstruction traced 58 central operations: 48 had prior whole-use analogues, and each of the remaining ten had prior substantive constituents; the decisive combinations required analytic, arithmetic, and geometric routes to meet on a common mathematical host \citep{askianakis2026recombining}. This structure yields a prospective experiment. Freeze a formal library, identify candidate theorem closures before training or proof search, predict the held-out theorems they should support, and intervene by deleting, mismatching, or counterfactually replacing premises. The measured endpoint is theorem capability, and the causal variable is whether the required constraints remain jointly satisfiable in one active pool.

\section{Related Work}
\label{sec:related}

Multitask learning uses parallel training signals and shared representations to support transfer \citep{caruana1997multitask}. Curriculum learning shows that example order changes optimization outcomes \citep{bengio2009curriculum}. The present matched-exposure experiment combines these concerns at the functional-readout level: it fixes data quantity and update count, changes whether complementary constraint families remain jointly active, and measures the resulting unseen margin.

Systematic composition remains difficult when training examples do not identify the required recombination \citep{lake2018systematicity}. Relational inductive bias supplies architectural machinery for entities and relations \citep{battaglia2018relational}. Our models receive no explicit endpoint composition operator. The intervention lies in the relation structure of the data and its temporal organization.

Evolution strategies optimize parameters from scalar evaluations without differentiating the model \citep{salimans2017evolution}. We use derivative-free population search as a necessity test for the internal dynamics. Its success shows that the finite-response chain in Equations~\ref{eq:update}--\ref{eq:accumulation} is defined by realized state changes rather than a particular derivative computation.

\section{Conclusion}
\label{sec:conclusion}

The experiments extend the internal dynamics of unseen capability formation. Compatible constraint families select a common functional solution. A training operator writes their fitted consequences into a shared state. When complementary families remain jointly active, unseen true-answer margins acquire a positive population direction and cross the capability boundary. Equal cumulative exposure in separate phases produces the opposite margin direction in the matched modular system.

This process does not depend on short relations, lookup-only models, or gradient descent. One Transformer produces direct endpoint capability across one to 32 links, a middle-link intervention redirects its answer, and scalar-loss population search reproduces the same structure-dependent crossing in Transformer state. Controlled alien language supplies the semantic extension: overlapping expressions identify a lexicon, blocked overlap leaves the intended meanings unresolved, and a counterfactual lexicon redirects held-out composition while the English reference capability remains intact.

These results identify three distinct roles in training. Compatibility determines the solution, the training operator realizes known constraints in model state, and the training pool determines whether complementary constraints can act together. Capability is the boundary crossing of the resulting functional response.

\paragraph{Evidence and reproducibility.}
The release preserves frozen protocols, all reported runs, raw metric trajectories, item-level outcomes, model checkpoints, run manifests, figure-source tables, plotting code, and validation reports. Figures use run-level observations and explicit source tables. All frozen confirmatory runs are retained, and pilot runs remain separately labeled.

\bibliography{references}

\begin{thebibliography}{9}
\providecommand{\natexlab}[1]{#1}
\providecommand{\url}[1]{\texttt{#1}}
\expandafter\ifx\csname urlstyle\endcsname\relax
  \providecommand{\doi}[1]{doi: #1}\else
  \providecommand{\doi}{doi: \begingroup \urlstyle{rm}\Url}\fi

\bibitem[Askianakis(2026)]{askianakis2026recombining}
Leonidas Askianakis.
\newblock Recombining earlier mathematics in an {AI}-assisted proof: The
  {Alp{\"o}ge--Claude Lean} proof of the {Riemann} hypothesis.
\newblock \emph{arXiv preprint arXiv:2612.00887}, 2026.
\newblock \doi{10.48550/arXiv.2612.00887}.

\bibitem[Battaglia et~al.(2018)]{battaglia2018relational}
Peter~W. Battaglia et~al.
\newblock Relational inductive biases, deep learning, and graph networks.
\newblock \emph{arXiv preprint arXiv:1806.01261}, 2018.
\newblock \doi{10.48550/arXiv.1806.01261}.

\bibitem[Bengio et~al.(2009)Bengio, Louradour, Collobert, and
  Weston]{bengio2009curriculum}
Yoshua Bengio, J{\'e}r{\^o}me Louradour, Ronan Collobert, and Jason Weston.
\newblock Curriculum learning.
\newblock In \emph{Proceedings of the 26th Annual International Conference on
  Machine Learning}, pp.\  41--48, 2009.
\newblock \doi{10.1145/1553374.1553380}.

\bibitem[Caruana(1997)]{caruana1997multitask}
Rich Caruana.
\newblock Multitask learning.
\newblock \emph{Machine Learning}, 28\penalty0 (1):\penalty0 41--75, 1997.
\newblock \doi{10.1023/A:1007379606734}.

\bibitem[Lake \& Baroni(2018)Lake and Baroni]{lake2018systematicity}
Brenden~M. Lake and Marco Baroni.
\newblock Generalization without systematicity: On the compositional skills of
  sequence-to-sequence recurrent networks.
\newblock In \emph{Proceedings of the 35th International Conference on Machine
  Learning}, volume~80 of \emph{Proceedings of Machine Learning Research}, pp.\
   2873--2882, 2018.

\bibitem[{Lean FRO and the Mathlib Initiative}(2026)]{lean2026rh}
{Lean FRO and the Mathlib Initiative}.
\newblock Lean verification of the {Riemann Hypothesis}.
\newblock
  \url{https://leanprover-community.github.io/blog/posts/riemann-hypothesis/},
  2026.

\bibitem[Salimans et~al.(2017)Salimans, Ho, Chen, Sidor, and
  Sutskever]{salimans2017evolution}
Tim Salimans, Jonathan Ho, Xi~Chen, Szymon Sidor, and Ilya Sutskever.
\newblock Evolution strategies as a scalable alternative to reinforcement
  learning.
\newblock \emph{arXiv preprint arXiv:1703.03864}, 2017.
\newblock \doi{10.48550/arXiv.1703.03864}.

\bibitem[Wang(2026{\natexlab{a}})]{anonymous2026bridges}
Mian Wang.
\newblock Algebraic generalization through coherent bridges: Grokking as a
  delayed regime.
\newblock \emph{arXiv preprint arXiv:2612.03180}, 2026{\natexlab{a}}.

\bibitem[Wang(2026{\natexlab{b}})]{anonymous2027tli}
Mian Wang.
\newblock Unified dynamics of training, learning, and inference in neural
  networks.
\newblock \emph{arXiv preprint arXiv:2611.01345}, 2026{\natexlab{b}}.

\end{thebibliography}
\bibliographystyle{tmlr}

\appendix

\section{Configuration Ledger}
\label{app:config}

\begin{table}[H]
\centering
\small
\setlength{\tabcolsep}{4pt}
\caption{Model and training configurations.}
\label{tab:config}
\begin{tabular}{>{\raggedright\arraybackslash}p{0.19\linewidth}>{\raggedright\arraybackslash}p{0.34\linewidth}>{\raggedright\arraybackslash}p{0.37\linewidth}}
\toprule
Experiment & Model & Training \\
\midrule
Constraint pools & 2-layer, 4-head, width-64 post-norm Transformer & AdamW, learning rate $10^{-3}$, $(\beta_1,\beta_2)=(0.9,0.98)$, $\epsilon=10^{-8}$, weight decay $0.1$, batch 512 \\
Long range & 2-layer, 4-head atomic-node Transformer, width 64, feed-forward width 128, 107,328 parameters & AdamW, learning rate $0.005$, no decay, 2,000 full-batch updates, cosine schedule \\
Derivative-free & 2-layer, 2-head Transformer, width 8, feed-forward width 16, 1,768 searched parameters & Antithetic population ES, population 256, 1,000 generations, noise scale $0.05$, step size $0.02$, scalar local losses, no backpropagation \\
Minimal calibrations & 64-dimensional ACB/CSSN-node chains; 16-dimensional atomic CEM model & AdamW length sweep; population 4,096 for 400 generations, no gradient evaluations \\
Alien language & 2-layer, 4-head sentence-matching Transformer, width 128, feed-forward width 512, dropout $0.1$, dot-product object readout & AdamW, learning rate $5\times10^{-4}$, decay $0.01$, batch 256, 4 English epochs and 6 mixed alien epochs \\
\bottomrule
\end{tabular}
\end{table}

\section{Sequential Intervention Audit}
\label{app:sequential}

The registered endpoint of the sequential intervention is capability on the 2,304 targets absent from all schedules. Table~\ref{tab:sequential-audit} reports the pool-internal endpoints as an execution audit. Joint training fits both pools and forms the unseen capability. Each sequential order fits its active second-phase pool, yet leaves the unseen set at zero in every seed.

\begin{table}[H]
\centering
\small
\setlength{\tabcolsep}{4pt}
\caption{Endpoint audit for the matched 60,000-update schedules. Ranges span seeds 101, 202, and 303. A/B holdout sets are deterministic within-pool partitions; Novel is the registered 2,304-target endpoint.}
\label{tab:sequential-audit}
\begin{tabular}{lccccc}
\toprule
Schedule & Train A & A holdout & Train B & B holdout & Novel \\
\midrule
Joint & 100\% & 100\% & 100\% & 100\% & 100\% \\
A$\rightarrow$B & 30.27--31.25\% & 45.83--50.00\% & 100\% & 100\% & 0\% \\
B$\rightarrow$A & 100\% & 64.84--100\% & 10.19--31.25\% & 16.67--50.00\% & 0\% \\
\bottomrule
\end{tabular}
\end{table}

\section{Exact Controlled-Model Formulations}
\label{app:formulations}

For the Transformer length experiment, node $(k,i)$ is represented by
\begin{equation}
h_{k,i}=W_o\operatorname{Pool}\!\left(
\operatorname{Tr}\left([c,d_k,u_{16k+i}]+P\right)\right),
\label{eq:transformer-node}
\end{equation}
where $c$ is the class token, $d_k$ the domain token, $u_{16k+i}$ the atomic domain--object token, $P$ the three-position embedding, and $\operatorname{Tr}$ the two-layer Transformer encoder. Let $\pi_k$ be the observed correspondence from domain $k$ to $k+1$, and let $\mathcal E$ contain the trained adjacent relations. The fitted objective is
\begin{equation}
\mathcal L_{\mathrm{chain}}
=\frac{1}{|\mathcal E|}\sum_{k\in\mathcal E}\frac1{16}\sum_{i=1}^{16}
\left\|h_{k,i}-h_{k+1,\pi_k(i)}\right\|_2^2
+100\,\frac1{16}\sum_{i=1}^{16}\left\|h_{0,i}-a_i\right\|_2^2,
\label{eq:chain-loss}
\end{equation}
where $a_i$ is a fixed unit-norm anchor code. The cut control removes the middle edge and independently anchors the right component. The random control redraws the middle permutation during training; the counterfactual control fixes one changed middle permutation. Direct endpoint prediction uses
\begin{equation}
s(i,j)=-\left\|h_{0,i}-h_{K,j}\right\|_2^2,
\qquad
\widehat j(i)=\arg\max_j s(i,j).
\label{eq:endpoint-score}
\end{equation}

The derivative-free Transformer uses the same local-relation and endpoint objectives with three domains and replaces AdamW by antithetic population evolution. It receives scalar local-relation loss only. The atomic calibration uses Equation~\ref{eq:chain-loss} with $h_{k,i}$ replaced by a 16-dimensional lookup $z_{k,i}$. Its cross-entropy method samples
\begin{equation}
\theta_t^{(r)}=\mu_t+\sigma_t\odot\epsilon^{(r)},
\end{equation}
evaluates only the scalar local-relation objective, retains the best $6.25\%$ as $E_t$, and updates
\begin{equation}
\mu_{t+1}=0.8\,\operatorname{mean}(E_t)+0.2\mu_t,
\qquad
\sigma_{t+1}=\max\!\left(0.8\,\operatorname{sd}(E_t)+0.2\sigma_t,10^{-4}\right).
\label{eq:cem-update}
\end{equation}
Antithetic samples make the 4,096-member population symmetric around $\mu_t$. The search receives neither the A$\rightarrow$C endpoint map nor its accuracy.

\section{Complete Long-Range Endpoint Ledger}
\label{app:long}

\begin{table}[H]
\centering
\small
\caption{Transformer direct endpoint accuracy. Each cell lists seeds 101, 202, and 303.}
\label{tab:long}
\begin{tabular}{lccccc}
\toprule
System & L1 & L4 & L8 & L16 & L32 \\
\midrule
Transformer complete & 16,16,16 & 16,16,16 & 16,16,16 & 16,16,16 & 16,16,16 \\
\bottomrule
\end{tabular}
\end{table}

\begin{table}[H]
\centering
\small
\caption{Transformer length-32 controls. Values are correct endpoints out of 16 for seeds 101, 202, and 303. CF changed and CF original evaluate the same counterfactual models under the changed and original endpoint maps.}
\label{tab:long-controls}
\begin{tabular}{lccccc}
\toprule
System & Complete & Cut & Random & CF changed & CF original \\
\midrule
Transformer & 16,16,16 & 0,0,0 & 0,1,2 & 16,16,16 & 0,0,0 \\
\bottomrule
\end{tabular}
\end{table}

\section{Minimal-System Calibrations}
\label{app:minimal}

The original algebraic compatibility bridge (ACB) lookup and fixed-parser
contextual semantic support network node (CSSN-node) systems are retained as
minimal calibrations of the same relation interventions. They are not used as
the main architecture evidence.

\begin{figure}[H]
\centering
\includegraphics[width=\linewidth]{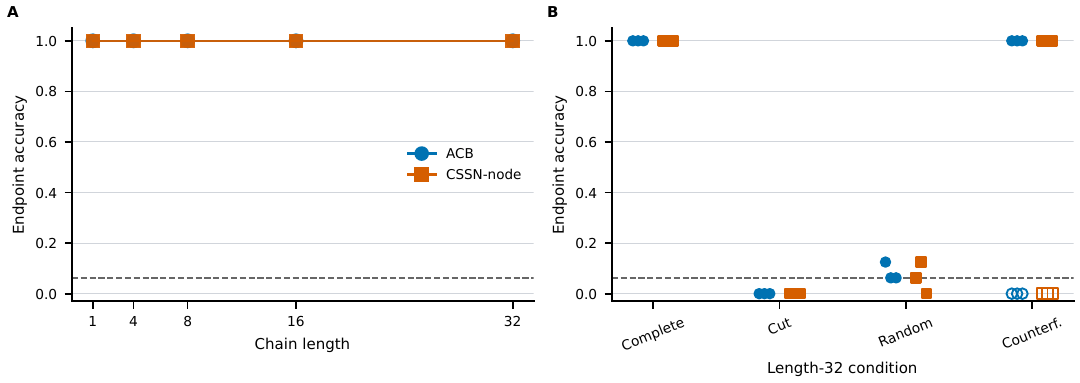}
\caption{Minimal-system calibrations. (A) Complete ACB and CSSN-node chains reach $16/16$ at every tested length. (B) At length 32, complete and counterfactual chains succeed, cut and random-incompatible controls fail, and open counterfactual markers show accuracy against the original endpoint. Points retain every seed; the dashed line is chance ($1/16$).}
\label{fig:minimal}
\end{figure}

\begin{table}[H]
\centering
\small
\caption{Minimal-system direct endpoint accuracy. Each cell lists seeds 101, 202, and 303.}
\label{tab:minimal-long}
\begin{tabular}{lccccc}
\toprule
System & L1 & L4 & L8 & L16 & L32 \\
\midrule
ACB complete & 16,16,16 & 16,16,16 & 16,16,16 & 16,16,16 & 16,16,16 \\
CSSN-node complete & 16,16,16 & 16,16,16 & 16,16,16 & 16,16,16 & 16,16,16 \\
\bottomrule
\end{tabular}
\end{table}

\begin{table}[H]
\centering
\small
\caption{Minimal-system length-32 controls. Values are correct endpoints out of 16 for seeds 101, 202, and 303.}
\label{tab:minimal-controls}
\begin{tabular}{lccccc}
\toprule
System & Complete & Cut & Random & CF changed & CF original \\
\midrule
ACB & 16,16,16 & 0,0,0 & 2,1,1 & 16,16,16 & 0,0,0 \\
CSSN-node & 16,16,16 & 0,0,0 & 1,2,0 & 16,16,16 & 0,0,0 \\
\bottomrule
\end{tabular}
\end{table}

\section{Derivative-Free Ledger}
\label{app:nongrad}

\begin{table}[H]
\centering
\small
\caption{Backpropagation-free Transformer endpoint accuracy. Each cell lists seeds 101, 202, and 303.}
\label{tab:transformer-nongrad}
\begin{tabular}{lcc}
\toprule
Condition & Changed/trained endpoint & Original endpoint \\
\midrule
Complete compatible & 16/16, 16/16, 16/16 & 16/16, 16/16, 16/16 \\
Cut & 1/16, 1/16, 1/16 & 1/16, 1/16, 1/16 \\
Random-incompatible & 0/16, 0/16, 0/16 & 0/16, 0/16, 0/16 \\
Counterfactual & 16/16, 16/16, 16/16 & 0/16, 0/16, 0/16 \\
\bottomrule
\end{tabular}
\end{table}

\begin{table}[H]
\centering
\small
\caption{Minimal atomic-model A$\rightarrow$C accuracy under population evolutionary training.}
\label{tab:nongrad}
\begin{tabular}{lccc}
\toprule
Condition & Seed 101 & Seed 202 & Seed 303 \\
\midrule
Complete compatible & 16/16 & 16/16 & 16/16 \\
Cut & 1/16 & 1/16 & 1/16 \\
Random-incompatible & 0/16 & 0/16 & 0/16 \\
Counterfactual changed & 16/16 & 16/16 & 16/16 \\
Counterfactual original & 0/16 & 0/16 & 0/16 \\
\bottomrule
\end{tabular}
\end{table}

\section{Semantic Ledger}
\label{app:semantic}

Let $w_f(v)$ denote the opaque word for value $v\in\mathbb Z_8$ in property family $f\in\{1,2,3,4\}$. The coherent support contains the 64 sets
\begin{equation}
S_{a,b}=\{w_1(a),w_2(b),w_3(a+b),w_4(a+2b)\},
\qquad a,b\in\mathbb Z_8,
\label{eq:alien-coherent}
\end{equation}
with arithmetic modulo 8. For example, $S_{1,2}$ contains the four values $(1,2,3,5)$. Across all $(a,b)$, every word has a unique co-occurrence signature. The blocked support instead uses $B_{a,b}=\{w_1(a),w_2(a),w_3(b),w_4(b)\}$. Thus $w_1(v)$ and $w_2(v)$ have identical incidence for each $v$, as do $w_3(v)$ and $w_4(v)$, yielding 16 indistinguishable pairs. Word order is shuffled in each query, and the model receives no family label.

\begin{table}[H]
\centering
\small
\caption{\raggedright Held-out alien semantic accuracy. Random and counterfactual columns report intended/counterfactual evaluation.}
\label{tab:semantic}
\begin{tabular}{ccccc}
\toprule
Seed & Coherent intended & Blocked intended & Random I/CF & Counterfactual I/CF \\
\midrule
101 & 99.83\% & 28.05\% & 11.67/10.55\% & 0.00/99.90\% \\
202 & 99.73\% & 22.88\% & 8.79/10.64\% & 0.05/99.17\% \\
303 & 99.98\% & 25.27\% & 8.91/9.42\% & 0.00/99.93\% \\
\bottomrule
\end{tabular}
\end{table}

\end{document}